\documentclass[11pt]{article}
\usepackage[preprint]{acl}
\usepackage{times}
\usepackage{latexsym}
\usepackage[T1]{fontenc}
\usepackage[utf8]{inputenc}
\usepackage{microtype}
\usepackage{inconsolata}
\usepackage{graphicx}
\usepackage{amsmath,amssymb}
\usepackage{booktabs,multirow}
\usepackage{tikz}
\usepackage{flafter}

\newcommand{\pend}[1]{\textcolor{red}{\textbf{#1}}}
\newcommand{\notapp}{n/a}

\title{SlidingPillar: Sliding-Window Attention in the BEV Transformer of PillarDETR for Real-Time 3D Object Detection}
\author{Smit Kadvani$^{1}$ \quad Shriya Gumber$^{2}$ \quad
        Sai Srinivas$^{1}$ \quad Reetu Singh$^{1}$ \\
        $^{1}$Independent Researcher \quad $^{2}$University of Southern California \\
        \texttt{smit.kadvani@gmail.com} \quad \texttt{sgumber@usc.edu} \\
        \texttt{saisrinivas789@gmail.com} \quad \texttt{reetu2624@gmail.com}}

\begin{document}
\maketitle

\begin{abstract}
An object query in a LiDAR detector has an estimated position. How much does it gain by reading features far from that position?
We test this question in a reimplementation of PillarDETR, replacing dense decoder attention with a window that follows each predicted box and extending encoder attention to finer resolutions.
On the KITTI grid, a radius of three cells cuts the number of spatial keys per query from 70,308 to 147.
Yet median inference time on an NVIDIA A10G rises from 41.7 to 72.1\,ms under FP16 autocast. Both attention stages take longer; the encoder accounts for most of the difference.
In FP32 the ordering reverses.
Across five window radii, KITTI Moderate mAP ranges from 32.5 to 34.6 without a monotonic trend. Learned deformable sampling reaches 37.3 mAP at 68.3\,ms.
Our dense control did not converge under the shared training schedule, so it cannot establish the accuracy cost of restricting attention.
The spatial pair count predicts neither the fastest detector nor the best sampling rule on this setup.
\end{abstract}

\section{Introduction}
It takes just 147 feature locations to cover a seven-by-seven window at three resolutions. The decoder in our dense implementation of PillarDETR instead reads 70,308 locations for each proposed object. If a car's position is already known approximately, much of that work seems unnecessary. The question is whether removing it saves time on the device that runs the detector.

\citet{pillardetr} introduced the detector that motivates this experiment: a pillar encoder, a convolutional feature pyramid and a transformer that predicts a set of 3D boxes. Those components and the published detector results belong to that earlier work. Here we reimplement the detector to vary where attention can read. The comparisons below use runs from the present study, not published PillarDETR scores or checkpoints.

The distinction between counting keys and timing a detector matters twice. In the decoder, a single dense operation can be cheaper than gathering many small windows. In the encoder, restricting each token's view makes it possible to process a finer grid, but each additional token still needs projections and a feed-forward network. We measure both stages and vary the radius independently within the windowed design. This lets us separate the effect of reading more keys from the cost of switching implementations.

\section{Related work}
\paragraph{Where to restrict attention.}
PointPillars converts a point cloud into a regular bird's-eye-view (BEV) grid \citep{pointpillars}. PillarDETR pairs a pillar representation with a set-prediction head derived from RT-DETR \citep{pillardetr,rtdetr}. A cell at a given pyramid level represents the same distance in metres whether it lies near the sensor or far from it. That makes a local window a reasonable proposal for finding the sides of a box. It does not imply that a query can find an object from a poor initial position or infer an occluded object without context.

Swin uses shifted partitions so that image tokens can exchange information across window boundaries \citep{swin}. DSVT groups occupied voxels into sets for local attention in a sparse 3D backbone \citep{dsvt}. We use partitions in the encoder, but the main unit of comparison in the decoder is a moving box hypothesis, not a partition of the scene. The closest alternative there is deformable attention: it learns offsets and interpolates features instead of enumerating a fixed set of integer offsets \citep{deformable_detr}.

\paragraph{What a pair count omits.}
An exact dense attention kernel can avoid writing the entire score matrix to device memory \citep{flashattention}. A local decoder evaluates fewer scores but must locate and gather its keys for each query. Which operation costs less depends on the kernel and precision. The same gap between a reduced work count and observed latency appears outside detection: for quantized LLM serving, lower bit-width roughly doubles decode speed only while the run stays memory-bandwidth bound, and the gain vanishes once the device is compute-bound \citep{quantized_serving}. We therefore compare wall-clock times at matched precision and give operator timings separately from whole-detector timings.

\section{Method}
\subsection{Two changes to the attention support}
Our control and windowed detectors share the pillar encoder, backbone, feature pyramid, query selection and box heads. On the KITTI grid, pillars are $0.16$\,m wide and the three feature levels have strides 2, 4 and 8. Their shapes are $248\times216$, $124\times108$ and $62\times54$. The decoder refines 300 queries over six layers, each with eight attention heads and a feature width of 256.

\paragraph{Encoder.}
The dense control applies three self-attention layers to the coarsest level only. SlidingPillar partitions each level into $8\times8$ windows for its first layer, shifts the partition by four cells for the second, and retains dense attention on the coarsest level for the third. The first two layers thus process 70,308 rather than 3,348 tokens per layer. Counting 64 slots per real token gives 4.50 million spatial pairs in a windowed layer before accounting for padding, versus 11.21 million in a dense coarse layer. This accounting excludes projections and feed-forward work.

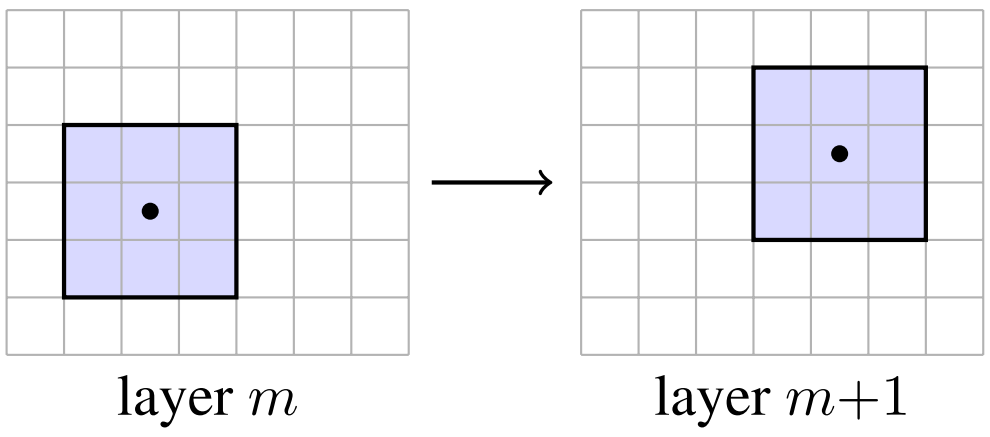
\begin{figure}[t]
\centering
\begin{tikzpicture}[x=3.8mm,y=3.8mm]
  \foreach \origin/\leftedge/\bottomedge/\cx/\cy/\layer in
      {0/1/1/2.5/2.5/m,10/3/2/4.5/3.5/m{+}1} {
    \begin{scope}[xshift=\origin*3.8mm]
      \fill[blue!15] (\leftedge,\bottomedge) rectangle ++(3,3);
      \draw[step=3.8mm,gray!60,thin] (0,0) grid (7,6);
      \draw[thick] (\leftedge,\bottomedge) rectangle ++(3,3);
      \fill (\cx,\cy) circle[radius=1.6pt];
      \node[below] at (3.5,0) {layer $\layer$};
    \end{scope}
  }
  \draw[->,thick] (7.4,3) -- (9.5,3);
\end{tikzpicture}
\caption{One query on one feature level ($k=1$, no dilation). The dot is the current box centre; the outlined cells are the spatial keys. Refining the centre moves the window without increasing its size.}
\label{fig:sliding_attention}
\end{figure}

\paragraph{Decoder.}
Dense cross-attention reads every location of every level. For query-centric sliding-window cross-attention, we map the current normalized box centre $(x,y)$ to the nearest cell centre on each level $l$: round $(x W_l-0.5,y H_l-0.5)$. From that cell we gather offsets $(d_l u,d_l v)$ with $u,v\in\{-k,\ldots,k\}$, where $k$ is the radius and $d_l$ the dilation. Figure~\ref{fig:sliding_attention} illustrates what changes from one layer to the next.
The attention logits include a learned bias for each head, level and offset. One softmax covers all levels; out-of-bounds slots are masked. A learned null key and value remain available even when no spatial slot is valid.

With the same radius on all three levels, the spatial slots per query $K$ and the reduction relative to dense attention $\rho$ are
\begin{equation}
  K=3(2k+1)^2,\qquad \rho=70{,}308/K.
  \label{eq:cost}
\end{equation}
At $k=3$, the count falls from 21,092,400 spatial pairs per decoder layer to 44,100. These counts exclude the non-spatial null slot. With unit dilation the seven cells span 2.24, 4.48 and 8.96\,m at the three levels. The default uses $d=(1,1,2)$: it samples alternate cells on the coarsest level without increasing the key count.

\subsection{Comparisons}
We train separate models at $k=1,2,3,5,7$. At $k=3$ we also remove the encoder shift, remove decoder dilation, or use a hybrid schedule. The hybrid doubles the offset spacing for the first three decoder layers and restores unit spacing for the final three. Only layer three reads the entire coarsest level, for 3,446 spatial keys per query in that layer instead of 147. Finally, a deformable decoder predicts four sample locations per level per head while retaining the windowed encoder. Unlike the dense-to-windowed comparison, this last comparison changes the decoder without changing the encoder.

\subsection{Training and timing}
\paragraph{Detection.}
We use the KITTI training/validation split of 3,712/3,769 frames \citep{kitti}. Our metric is validation 3D AP at 40 recall positions; the IoU thresholds are 0.7 for cars and 0.5 for pedestrians and cyclists. Headline mAP averages the three Moderate APs. We use the same from-scratch AdamW schedule for the main comparisons: 80 epochs, one-cycle peak learning rate $5\times10^{-4}$, weight decay 0.01 and effective batch size 16. The largest window uses micro-batches of two with eight accumulation steps; other runs use four with four steps. We select checkpoints by validation performance. Dense, $k=1$, $k=3$ and deformable have three seeds each. Other main configurations have one; their scores are observations, not estimates of between-seed variation.


\begin{table*}[t]
\centering
\begingroup
\small
\setlength{\tabcolsep}{4pt}
\begin{tabular}{@{}lrrrrrrr@{}}
\toprule
 & \multicolumn{3}{c}{PillarDETR (dense)} & \multicolumn{3}{c}{SlidingPillar ($k=3$)} & Dense / window \\
\cmidrule(lr){2-4}\cmidrule(lr){5-7}
Stage & p50 & p90 & IQR & p50 & p90 & IQR & p50 time \\
\midrule
Pillar Feature Net & $3.91$ & $3.98$ & $0.06$ & $3.92$ & $4.01$ & $0.11$ & $1.00\times$ \\
CSP backbone & $4.90$ & $4.91$ & $0.01$ & $4.91$ & $4.93$ & $0.01$ & $1.00\times$ \\
PANet neck & $6.01$ & $6.02$ & $0.01$ & $6.02$ & $6.03$ & $0.01$ & $1.00\times$ \\
BEV encoder self-attention & $10.78$ & $10.86$ & $0.06$ & $34.76$ & $34.95$ & $0.15$ & $0.31\times$ \\
Decoder cross-attention & $14.14$ & $14.55$ & $0.15$ & $20.24$ & $21.09$ & $0.79$ & $0.70\times$ \\
Prediction heads & $1.88$ & $1.98$ & $0.04$ & $1.88$ & $2.01$ & $0.12$ & $1.00\times$ \\
NMS-free post-processing & $0.36$ & $0.38$ & $0.02$ & $0.36$ & $0.39$ & $0.02$ & $0.99\times$ \\
\midrule
Stage sum & $42.00$ & $42.58$ & $0.26$ & $72.20$ & $73.25$ & $1.05$ & $0.58\times$ \\
End to end & $41.68$ & $42.01$ & $0.23$ & $72.10$ & $73.17$ & $0.88$ & $0.58\times$ \\
\bottomrule
\end{tabular}
\par\endgroup
\caption{A10G inference latency (ms) on a synthetic batch of one, with FP16 autocast. Statistics cover 200 iterations after 50 warm-ups. The stage sum includes per-stage synchronization; end-to-end timing does not.}
\label{tab:latency_breakdown}
\end{table*}

\paragraph{Latency.}
Timing uses synthetic LiDAR input at the KITTI grid size, not the validation frames used to measure AP. On a single NVIDIA A10G (PyTorch 2.12.1, CUDA 13.0), we reuse a device-resident batch of one, discard 50 warm-up iterations and time 200 forward passes. Our primary latency is the median of uninstrumented end-to-end passes under eager FP16 autocast. We time stages separately with synchronization at their boundaries; their sum is not the end-to-end measurement. Host-to-device transfer and sensor acquisition are outside both measurements.

\section{Results}
\subsection{Fewer pairs, longer inference}
The dense detector takes 41.68\,ms; the default windowed detector takes 72.10\,ms. The stage breakdown in Table~\ref{tab:latency_breakdown} locates most of the extra time in the encoder: its median rises by 23.98\,ms. The windowed encoder applies projections and feed-forward layers at finer resolutions even though attention within each window is small. By contrast, the unchanged backbone takes about 4.9\,ms in either model.

The decoder also becomes slower, from 14.14 to 20.24\,ms. In an isolated FP16 cross-attention call at these shapes, the fused dense path takes 1.01\,ms and the windowed gather 1.53\,ms. Widening the window from 27 to 363 slots ($k=1$ to $5$) changes end-to-end latency by less than 0.3\,ms in the per-configuration timings. At 675 slots ($k=7$), latency rises to 76.82\,ms. This pattern is consistent with overhead that does not scale with the number of scores. The timings do not separate the costs of gathering, memory traffic and kernel launches.

Changing the precision changes the comparison. In FP32, dense cross-attention alone takes 12.40\,ms and the windowed operator 2.31\,ms; the complete detectors take 128.43 and 101.85\,ms, respectively. Compilation narrows the FP16 gap without reversing it. In matched \texttt{torch.compile} runs with maximum autotuning, the dense detector takes 29.00\,ms and the windowed detector 43.02\,ms. The same spatial pair counts apply to all three comparisons.

\subsection{What the detector learns}
The $k=3$ model scores $32.64\pm1.33$ Moderate mAP (mean and sample standard deviation over seeds). Increasing the radius does not give a consistent gain: the smallest window scores $33.08\pm2.34$, and the two widest score 34.61 and 32.47 in their single runs. Removing the shift, removing dilation or restoring a global coarse context layer gives 34.54, 34.13 and 34.29, respectively, also with one seed. These results do not identify an optimal fixed radius. They do not establish that the models are equivalent.

Learned sampling gives a clearer comparison. With the same encoder as the fixed windows, the deformable decoder reaches $37.31\pm1.22$ mAP at 68.28\,ms. Its measured mean is higher and its median latency lower than those of any fixed radius (Table~\ref{tab:pareto}). Relative to $k=3$, most of the difference is in cars and cyclists: their Moderate APs rise from 61.3 to 68.3 and from 31.0 to 36.6, respectively. Pedestrian AP remains low in both models.

\begin{table*}[t]
\centering
\begingroup
\small
\setlength{\tabcolsep}{4pt}
\begin{tabular}{@{}lcrrrrrrrc@{}}
\toprule
 & & & & \multicolumn{2}{c}{A10G} & KITTI & \multicolumn{2}{c}{nuScenes} & \\
\cmidrule(lr){5-6}\cmidrule(lr){8-9}
Variant & $k$ & Keys/query & $\rho$ & p50 (ms) & FPS & Mod.\ mAP & mAP & NDS & Pareto \\
\midrule
Dense & \notapp & $70{,}308$ & $1.0\times$ & $41.68$ & $24.0$ & $0.00$ & \pend{--} & \pend{--} & $\checkmark$ \\
\midrule
Window & $1$ & $27$ & $2604\times$ & $72.25$ & $13.8$ & $33.08$ & \pend{--} & \pend{--} & no \\
Window & $2$ & $75$ & $937\times$ & $72.20$ & $13.9$ & $33.09$ & \pend{--} & \pend{--} & no \\
Window & $3$ & $147$ & $478\times$ & $72.10$ & $13.9$ & $32.64$ & \pend{--} & \pend{--} & no \\
Window & $5$ & $363$ & $194\times$ & $72.02$ & $13.9$ & $34.61$ & \pend{--} & \pend{--} & no \\
Window & $7$ & $675$ & $104\times$ & $76.82$ & $13.0$ & $32.47$ & \pend{--} & \pend{--} & no \\
\midrule
Hybrid & $3$ & $3{,}446$ & $20.4\times$ & $73.34$ & $13.6$ & $34.29$ & \pend{--} & \pend{--} & no \\
Deformable & \notapp & learned & \notapp & $68.28$ & $14.6$ & $37.31$ & \pend{--} & \pend{--} & $\checkmark$ \\
\bottomrule
\end{tabular}
\par\endgroup
\caption{Checked variants are nondominated on batch-one median latency (lower) and mean KITTI moderate mAP (higher) among the rows shown. $\rho$ compares pair counts, not times. Hybrid entries for keys and $\rho$ describe layer 3 only ($100.9\times$ decoder-wide). Dashes mark results not run; n/a means inapplicable.}
\label{tab:pareto}
\end{table*}

\paragraph{What the dense control cannot tell us.}
The dense model is the fastest FP16 configuration but scores 0.00 mAP to the reported precision under the shared schedule. Follow-up runs reduced the learning rate, tightened gradient clipping, restricted dense cross-attention to the coarsest level, or extended training. Even the 240-epoch run reached only 0.77 mAP. We therefore have a timing comparison against dense attention, but no comparison against a well-trained dense detector's accuracy. Substituting a score from \citet{pillardetr} would mix training protocols and would not repair that control.

\section{Discussion}
The hypothesis behind the window was geometric: if the query is near the object, the cells needed to fit the box should be nearby. That hypothesis led to a correct prediction about the number of scores computed, but not about which model would be faster. The largest time penalty came from a different decision: spending the encoder's smaller pair budget on finer levels. The remaining penalty was visible even in a single FP16 decoder call. A useful next experiment would retain the dense control's coarse encoder and replace only its cross-attention, then time the same fixed windows with and without a fused gather.

The accuracy results distinguish two claims about locality. Reading more cells at fixed offsets did not consistently help. Choosing where to read, with a learned sparse sampler, did. The evidence supports choosing the deformable variant among the trained sparse models on this setup; it does not show that long-range evidence is unnecessary or that dense attention cannot perform better with another training recipe.

\section*{Limitations}
Detection accuracy was measured on one validation split, with the same split used for checkpoint selection. Most ablations have only one seed. No SlidingPillar measurement was made on nuScenes, Waymo or an indoor dataset. The latency runs use a fixed synthetic workload at batch size one; their percentiles do not describe variation across driving scenes. Neither an embedded device nor TensorRT was tested. The FP32 reversal is a concrete reason not to extrapolate the FP16 ordering to another runtime.

\section*{Ethics statement}
The evaluation uses recorded KITTI data and synthetic timing inputs. It does not test the detector in a vehicle. In particular, average latency and aggregate mAP do not establish a safe response time or reliable pedestrian detection.

\bibliography{references}

\appendix
\section{Accounting and operator measurements}
Table~\ref{tab:cost_model} gives the spatial counts behind Equation~\ref{eq:cost} and the unit-dilation extents for each radius. Its roofline values are estimates, not A10G timings.
Table~\ref{tab:microbench} times the operations separately in NumPy on a CPU. That separation mirrors other work that asks what remains measurable without a GPU \citep{lightweight_hallucination}: the CPU ratio is a real measurement of a different device, not a substitute for detector latency. At $k=3$ the full decoder cross-attention operator falls from 389.07 to 32.63\,ms. The CPU benefits from doing fewer dot products; that ratio cannot be used to predict batch-one inference time on a GPU with fused dense attention.


\begin{table}[htbp]
\centering
\begingroup
\small
\setlength{\tabcolsep}{3pt}
\begin{tabular}{@{}lrrrr@{}}
\toprule
 & & \multicolumn{2}{c}{Query--key pairs} & \\
\cmidrule(lr){3-4}
$k$ & Keys/query & Per layer & All layers & $\rho$ \\
\midrule
$1$ & $27$ & $8{,}100$ & $48{,}600$ & $2604\times$ \\
$2$ & $75$ & $22{,}500$ & $135{,}000$ & $937\times$ \\
$3$ & $147$ & $44{,}100$ & $264{,}600$ & $478\times$ \\
$5$ & $363$ & $108{,}900$ & $653{,}400$ & $194\times$ \\
$7$ & $675$ & $202{,}500$ & $1{,}215{,}000$ & $104\times$ \\
Dense & $70{,}308$ & $21{,}092{,}400$ & $126{,}554{,}400$ & $1.0\times$ \\
\bottomrule
\end{tabular}
\par\smallskip
\begin{tabular}{@{}lrrrrl@{}}
\toprule
 & \multicolumn{3}{c}{Extent (m)} & \multicolumn{2}{c}{Roofline estimate} \\
\cmidrule(lr){2-4} \cmidrule(lr){5-6}
$k$ & $s=2$ & $s=4$ & $s=8$ & ms/layer & Bound \\
\midrule
$1$ & $0.96$ & $1.92$ & $3.84$ & $0.1233$ & memory \\
$2$ & $1.60$ & $3.20$ & $6.40$ & $0.1528$ & memory \\
$3$ & $2.24$ & $4.48$ & $8.96$ & $0.1971$ & memory \\
$5$ & $3.52$ & $7.04$ & $14.08$ & $0.3298$ & memory \\
$7$ & $4.80$ & $9.60$ & $19.20$ & $0.5215$ & memory \\
Dense & \multicolumn{3}{c}{Global} & $0.8394$ & memory \\
\bottomrule
\end{tabular}
\par\endgroup
\caption{Decoder cost for $300$ queries and $6$ layers on the KITTI grid. $\rho$ is the dense/window pair-count ratio; extents assume unit dilation at stride $s$. Roofline times for NVIDIA A100-SXM4-80GB are estimates, not measurements.}
\label{tab:cost_model}
\end{table}


\begin{table*}[t]
\centering
\begingroup
\small
\setlength{\tabcolsep}{4pt}
\begin{tabular}{@{}lrrrrrrr@{}}
\toprule
 & & \multicolumn{3}{c}{Wall time (ms)} & & \multicolumn{2}{c}{Dense / kernel} \\
\cmidrule(lr){3-5}\cmidrule(lr){7-8}
Kernel & Keys/query & p50 & p10 & p90 & Iter./s & QK pairs & p50 time \\
\midrule
\multicolumn{8}{@{}l}{\textit{Decoder cross-attention}} \\
Dense & $70{,}308$ & $389.07$ & $382.78$ & $413.42$ & $2.57$ & $1.0\times$ & $1.00\times$ \\
Window, $k=1$ & $27$ & $19.10$ & $17.26$ & $19.61$ & $52.35$ & $2604\times$ & $20.37\times$ \\
Window, $k=2$ & $75$ & $25.39$ & $24.20$ & $26.45$ & $39.39$ & $937\times$ & $15.32\times$ \\
Window, $k=3$ & $147$ & $32.63$ & $32.22$ & $33.24$ & $30.65$ & $478\times$ & $11.93\times$ \\
Window, $k=5$ & $363$ & $55.80$ & $52.43$ & $65.06$ & $17.92$ & $194\times$ & $6.97\times$ \\
Window, $k=7$ & $675$ & $77.40$ & $77.09$ & $79.46$ & $12.92$ & $104\times$ & $5.03\times$ \\
Projections only & \notapp & $12.79$ & $12.73$ & $12.98$ & $78.16$ & \notapp & \notapp \\
\midrule
\multicolumn{8}{@{}l}{\textit{Encoder self-attention}} \\
Dense, coarse only & $3{,}348$ & $208.18$ & $204.10$ & $221.46$ & $4.80$ & $1.0\times$ & $1.00\times$ \\
Window, coarse only & $64$ & $23.60$ & $23.27$ & $28.52$ & $42.37$ & $52\times$ & $8.82\times$ \\
Window, all levels & $64$ & $486.24$ & $479.95$ & $518.97$ & $2.06$ & $2.49\times$ & $0.43\times$ \\
\bottomrule
\end{tabular}
\par\endgroup
\caption{Isolated NumPy CPU kernels (float32, $1$ BLAS thread, $9$ timed repeats). Ratios compare QK pair counts and median times to each panel's dense baseline. The all-level encoder processes more tokens than its coarse-only baseline.}
\label{tab:microbench}
\end{table*}

\section{Full ablation results}
Table~\ref{tab:window_sweep} reports the timing and memory measurements by configuration. The near-constant memory footprint from $k=1$ to $k=7$ is another difference between spatial slot counts and the cost of running the full model. Table~\ref{tab:accuracy_k} reports the corresponding accuracy by class and difficulty, including the coarse-only dense diagnostic. Error bars denote between-seed variation, not uncertainty over KITTI frames.

The six tables are generated from the configuration, cost-model outputs and measurement files in the \href{https://github.com/smitkadvani/SlidingPillar}{SlidingPillar repository}. The per-seed records distinguish runs on the shared schedule from follow-up runs. A missing measurement is not a zero.

\begin{table*}[t]
\centering
\begingroup
\small
\setlength{\tabcolsep}{4pt}
\begin{tabular}{@{}lcrrrrrr@{}}
\toprule
 & & & \multicolumn{3}{c}{Latency (ms)} & & Peak memory \\
\cmidrule(lr){4-6}
Variant & $k$ & Keys/query & p50 & p90 & IQR & FPS & (MB) \\
\midrule
Dense & \notapp & $70{,}308$ & $41.68$ & $42.01$ & $0.23$ & $24.0$ & $525.5$ \\
\midrule
Window & $1$ & $27$ & $72.25$ & $72.74$ & $0.35$ & $13.8$ & $940.7$ \\
Window & $2$ & $75$ & $72.20$ & $72.93$ & $0.48$ & $13.9$ & $940.7$ \\
Window & $3$ & $147$ & $72.10$ & $73.17$ & $0.88$ & $13.9$ & $940.8$ \\
Window & $5$ & $363$ & $72.02$ & $72.83$ & $0.38$ & $13.9$ & $940.8$ \\
Window & $7$ & $675$ & $76.82$ & $77.12$ & $0.24$ & $13.0$ & $940.9$ \\
\midrule
No shift & $3$ & $147$ & $70.49$ & $70.95$ & $0.31$ & $14.2$ & $922.8$ \\
No dilation & $3$ & $147$ & $72.00$ & $72.50$ & $0.25$ & $13.9$ & $940.8$ \\
Hybrid & $3$ & $3{,}446$ & $73.34$ & $74.14$ & $0.50$ & $13.6$ & $942.3$ \\
Deformable & \notapp & learned & $68.28$ & $68.72$ & $0.26$ & $14.6$ & $939.3$ \\
\bottomrule
\end{tabular}
\par\endgroup
\caption{Per-configuration A10G timings by window radius ($k$) and variant. Each run used a single synthetic frame with FP16 autocast; FPS is $1000/\mathrm{p50}$. Hybrid uses global coarse attention only in layer 3; its other layers use the same keys as the $k=3$ window.}
\label{tab:window_sweep}
\end{table*}

\begin{table*}[t]
\centering
\begingroup
\small
\setlength{\tabcolsep}{3pt}
\begin{tabular}{@{}lccrrrrrrrrrr@{}}
\toprule
 & & & \multicolumn{3}{c}{Car} & \multicolumn{3}{c}{Pedestrian} & \multicolumn{3}{c}{Cyclist} & mAP \\
\cmidrule(lr){4-6}\cmidrule(lr){7-9}\cmidrule(lr){10-12}
Variant & $k$ & Seeds & Easy & Mod. & Hard & Easy & Mod. & Hard & Easy & Mod. & Hard & Mod. \\
\midrule
Dense & \notapp & $3$ & $0.0$ & $0.0$ & $0.0$ & $0.0$ & $0.0$ & $0.0$ & $0.0$ & $0.0$ & $0.0$ & $0.00$ \\
\quad $\pm$ SD &  &  & $0.0$ & $0.0$ & $0.0$ & $0.0$ & $0.0$ & $0.0$ & $0.0$ & $0.0$ & $0.0$ & $0.00$ \\
Dense, coarse & \notapp & $1$ & $0.0$ & $0.0$ & $0.0$ & $0.0$ & $0.0$ & $0.0$ & $0.0$ & $0.0$ & $0.0$ & $0.00$ \\
\midrule
Window & $1$ & $3$ & $68.5$ & $60.8$ & $57.1$ & $8.8$ & $7.2$ & $7.0$ & $45.4$ & $31.2$ & $29.0$ & $33.08$ \\
\quad $\pm$ SD &  &  & $1.6$ & $1.0$ & $1.1$ & $2.4$ & $1.9$ & $2.0$ & $6.1$ & $4.3$ & $3.7$ & $2.34$ \\
Window & $2$ & $1$ & $67.5$ & $59.9$ & $56.4$ & $10.4$ & $8.2$ & $7.9$ & $49.9$ & $31.2$ & $28.9$ & $33.09$ \\
Window & $3$ & $3$ & $70.4$ & $61.3$ & $57.0$ & $7.1$ & $5.7$ & $5.6$ & $46.0$ & $31.0$ & $28.8$ & $32.64$ \\
\quad $\pm$ SD &  &  & $1.1$ & $1.1$ & $1.1$ & $1.7$ & $1.6$ & $1.7$ & $3.5$ & $2.9$ & $2.6$ & $1.33$ \\
Window & $5$ & $1$ & $71.5$ & $62.7$ & $58.7$ & $9.2$ & $7.2$ & $7.0$ & $48.2$ & $34.0$ & $31.4$ & $34.61$ \\
Window & $7$ & $1$ & $68.7$ & $59.2$ & $55.2$ & $9.4$ & $7.5$ & $7.5$ & $45.7$ & $30.7$ & $28.0$ & $32.47$ \\
\midrule
No shift & $3$ & $1$ & $68.8$ & $60.5$ & $56.6$ & $9.3$ & $8.0$ & $7.9$ & $51.2$ & $35.0$ & $33.1$ & $34.54$ \\
No dilation & $3$ & $1$ & $71.5$ & $63.0$ & $58.6$ & $8.8$ & $7.6$ & $7.4$ & $44.1$ & $31.9$ & $29.4$ & $34.13$ \\
Hybrid & $3$ & $1$ & $70.8$ & $60.9$ & $57.4$ & $7.5$ & $6.5$ & $6.4$ & $50.9$ & $35.5$ & $33.2$ & $34.29$ \\
Deformable & \notapp & $3$ & $77.0$ & $68.3$ & $64.1$ & $8.3$ & $7.1$ & $7.0$ & $52.3$ & $36.6$ & $34.2$ & $37.31$ \\
\quad $\pm$ SD &  &  & $1.3$ & $1.0$ & $0.8$ & $0.1$ & $0.3$ & $0.5$ & $5.2$ & $2.5$ & $2.3$ & $1.22$ \\
\bottomrule
\end{tabular}
\par\endgroup
\caption{KITTI validation 3D AP (\%, 40 recall positions; IoU 0.7 for Car and 0.5 otherwise). Indented rows show one sample SD around the seed mean; zeros are rounded scores. Effective batch size was 16 throughout ($2\times8$ for $k=7$, $4\times4$ otherwise).}
\label{tab:accuracy_k}
\end{table*}

\end{document}